\documentclass[letterpaper]{article} 
\usepackage{aaai2027}  
\usepackage[hyphens]{url}  
\usepackage{graphicx} 
\usepackage{natbib}  
\usepackage{caption} 
\usepackage{booktabs}

\usepackage{amsmath}
\usepackage{amssymb}
\usepackage{array}
\usepackage{subcaption}
\usepackage{bm}

\title{DirectCrowd: Direct Clean-Target Prediction with Conditional Diffusion for Crowd Density Forecasting}

\author{Miaogen Ling\equalcontrib\corresponding, Yuchen Ni\equalcontrib, Yubao Sun}
\affiliations{
    School of Computer Science, School of Software,\\
    Nanjing University of Information Science and Technology, Nanjing, China\\
    mgling@nuist.edu.cn, yuchenni@nuist.edu.cn, sunyb@nuist.edu.cn
}

\begin{document}
\maketitle

\begin{abstract}

Anticipating crowd dynamics from historical density maps is challenging due to imperfect observations and uncertain future evolution. Existing deterministic forecasting methods often suffer from over-smoothed density maps with attenuated local density peaks. To overcome this limitation, we propose DirectCrowd, a conditional diffusion framework that reformulates crowd density forecasting as a generative prediction problem, producing future density maps with sharper spatial details and faithful crowd counts. Specifically, we develop DirectDiT, a patch-level conditional diffusion transformer that performs denoising directly in the original high-dimensional density space while predicting clean density maps instead of intermediate noise-related targets. To provide reliable conditions for diffusion, we develop an Adaptive Spatio-Temporal Transformer to jointly model spatial structures and temporal dynamics from visible tokens, followed by a Condition Construction Layer that transforms the resulting sparse representations into dense conditioning signals. Furthermore, we introduce a patch-wise count-aware loss that explicitly enforces local count consistency during diffusion training, complementing the velocity-space training objective for count-faithful density prediction. Extensive experiments on seven large-scale datasets demonstrate that DirectCrowd consistently achieves state-of-the-art performance, reducing the average Jensen--Shannon divergence by approximately $21\%$ compared with the strongest prior method.

\end{abstract}

\begin{links}
    \link{Code}{https://github.com/chainwsa/DirectCrowd}
\end{links}

\section{Introduction}
\label{sec:intro}

Predicting future crowd dynamics from historical density maps is critical for a wide range of crowd-aware applications, including autonomous navigation, collision avoidance~\citep{bera2017sociosense,trautman2015robot,jiang2025survey}, and public-space management. Most existing studies formulate this task as trajectory prediction~\citep{alahi2016social,gupta2018social,mangalam2021goals,salzmann2020trajectronpp}, which typically relies on accurate pedestrian detection and tracking. However, such prerequisites are often difficult to satisfy in unconstrained real-world environments, where miss-detections and tracking failures frequently occur, making downstream prediction tasks substantially more challenging~\citep{xu2024motion}. To reduce this dependence on individual trajectories, crowd density forecasting has emerged as a practical alternative, since it models future crowd evolution directly from historical density maps rather than through explicit pedestrian tracks.

\begin{figure}[t]
\centering
\includegraphics[width=\linewidth]{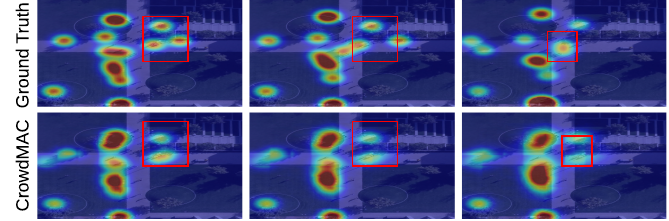}
\caption{Illustration of over-smoothed density forecasting. Boxes highlight local density peaks that appear in the ground truth but are weakened in the density maps predicted by CrowdMAC~\citep{fujii2025crowdmac}.}
\label{fig:motivation}
\end{figure}

Existing crowd density forecasting methods explore different ways to model the temporal dynamics of crowd density. PDFN~\citep{minoura2021density} uses a convolutional encoder--decoder to forecast patch-wise density dynamics in a compact latent space. MSCDP~\citep{wang2023mscdp} and \citet{wang2024dense} instead build on ConvLSTM backbones and additionally exploit raw video frames to form multi-modal inputs. Since historical density maps are typically produced by upstream crowd counting models, they inevitably contain missing regions and estimation errors. To improve robustness against these imperfect observations, CrowdMAC~\citep{fujii2025crowdmac} adopts a masked autoencoder (MAE) with a temporal-density-aware masking strategy. However, although existing methods investigate multi-modal inputs and various modeling designs, most of them adopt deterministic backbones that learn a one-to-one mapping from historical observations to future density maps. Since future crowd evolution is inherently uncertain, deterministic regression tends to approximate the conditional mean over the plausible futures, resulting in over-smoothed predictions with weakened local peaks, as illustrated in Fig.~\ref{fig:motivation}. PDFN also recognizes this averaging tendency.

Unlike deterministic regression, which estimates the conditional mean, a generative formulation can reduce such averaging and better preserve high-frequency details, as also observed in DiffMAE~\citep{wei2023diffmae}. This motivates reformulating crowd density forecasting as a conditional generation problem. Among existing generative models, diffusion models~\citep{ho2020denoising} are well suited because they learn complex conditional distributions through noise-conditioned denoising, enabling the generation of realistic and spatially detailed future density maps. However, directly applying an off-the-shelf diffusion model is insufficient for this task. To make diffusion more effective for crowd density forecasting, three key challenges must be addressed: (1) learning reliable conditions from imperfect observations, (2) recovering sharp spatial details in density maps, and (3) maintaining accurate crowd counts during generation.

To address the above challenges, we propose \textbf{DirectCrowd}, which integrates masked representation learning with a conditional diffusion framework for crowd density forecasting. To construct reliable conditions, we first adopt the multi-task and temporal-density-aware masking strategies from CrowdMAC to obtain sparse visible tokens. We then develop an Adaptive Spatio-Temporal Transformer (AST-former), which combines global spatial self-attention with a lightweight temporal branch to jointly model spatial structures and temporal dynamics from the visible tokens. Subsequently, we design a Condition Construction Layer (CCL) that transforms the sparse visible features produced by the AST-former into dense token-aligned conditioning features, effectively bridging the gap between masked representation learning and diffusion forecasting.

To faithfully recover fine-grained spatial details, the choice of denoising target is critical. Existing diffusion models, however, generally reconstruct clean density maps indirectly by predicting non-clean targets (e.g., noise or velocity), which are subsequently converted back to the clean data. As pointed out by JiT~\citep{li2025back}, such intermediate targets deviate from the underlying data manifold and are therefore more challenging to learn, especially in high-dimensional spaces. To address this issue, we develop \textbf{DirectDiT}, a patch-level conditional diffusion transformer that performs denoising directly in the original high-dimensional density space instead of a compressed latent space, preserving fine-grained spatial details throughout the diffusion process. Inspired by JiT, DirectDiT adopts the \(x\)-prediction paradigm~\citep{salimans2022progressive}, directly reconstructing clean density maps rather than intermediate noise-related targets. Meanwhile, the diffusion objective is formulated in velocity space, combining the optimization stability of velocity-space training with the representation advantages of clean-target prediction.

To ensure count-faithful density prediction, we further introduce a patch-wise count-aware loss that complements the velocity-space diffusion objective by explicitly enforcing local count consistency. Since the velocity loss is inherently dependent on the sampled diffusion time, the count-aware loss is adaptively weighted to maintain a proper optimization balance throughout the diffusion process.

Our main contributions are summarized as follows:
\begin{itemize}

\item We propose \textbf{DirectCrowd}, a conditional diffusion framework that reformulates crowd density forecasting as a conditional generation problem, mitigating the over-smoothing effect of deterministic regression.

\item To the best of our knowledge, this is the first framework to integrate masked representation learning with conditional diffusion for crowd density forecasting. Specifically, we develop the AST-former to jointly model spatial structures and temporal dynamics from visible tokens, together with the CCL to transform sparse encoded representations into dense conditioning signals.

\item We develop \textbf{DirectDiT}, a patch-level conditional diffusion transformer that performs denoising directly in the original high-dimensional density space and predicts clean density maps instead of intermediate noise-related targets, enabling better preservation of fine-grained density distributions.

\item We introduce a patch-wise count-aware loss that explicitly enforces local count consistency during diffusion training, complementing the velocity-space objective for count-faithful density prediction. Extensive experiments on seven benchmark datasets demonstrate state-of-the-art performance.
\end{itemize}

\begin{figure*}[t]
    \centering
    \includegraphics[width=\textwidth]{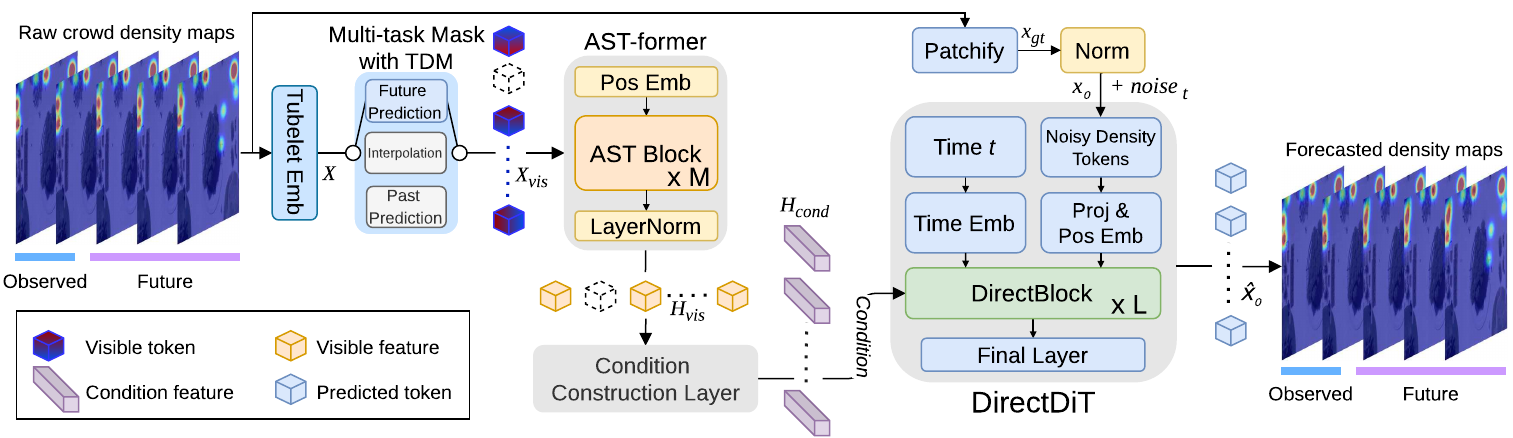}
    \caption{ Overview of DirectCrowd. The figure illustrates the training process for the future-prediction setting. }
    \label{fig:overview}
\end{figure*}

\section{Related Work}
\label{sec:related_work}

\subsection{Crowd Density Forecasting}

Unlike trajectory-based methods~\citep{salzmann2020trajectronpp,mangalam2021goals}, density-based forecasting avoids explicit tracking and predicts future crowd density maps directly from historical density maps. PDFN~\citep{minoura2021density} pioneered crowd density forecasting, representing each density map with spatial patches and learning their dynamics in a compact latent space. To capture motion cues beyond the density maps, MSCDP~\citep{wang2023mscdp} fuses video frames with density maps, while \citet{wang2024dense} jointly predict future density and trend maps and use them to refine individual trajectories. As in real-world applications the input density maps are produced by upstream perception modules~\citep{gao2020pcc,ling2026dsti} and are thus incomplete and inaccurate, CrowdMAC~\citep{fujii2025crowdmac} adapts a masked autoencoder to the task, combining multi-task masking with temporal-density-aware masking to remain robust to such imperfect observations. These methods, however, are mostly deterministic and do not model the distribution over plausible futures.

\subsection{Generative Forecasting in Spatiotemporal Domains}

Generative modeling has shown promising results in related crowd tasks. For crowd counting, CrowdDiff~\citep{ranasinghe2024crowddiff} employs conditional diffusion to generate high-fidelity density maps from a single image. For trajectory prediction, diffusion models have also achieved strong performance in modeling stochastic pedestrian motion, such as LED~\citep{mao2023led} and intention-aware diffusion~\citep{liu2026intention}. These successes motivate us to formulate crowd density forecasting as a conditional diffusion problem. However, unlike crowd counting, which relies on a single image, crowd density forecasting requires predicting future crowd distributions from historical observations. Therefore, the model must effectively encode temporal dependencies and evolving crowd dynamics into the condition features provided to the diffusion process, similar to the temporal consistency emphasized in diffusion-based video generation~\citep{ho2022imagen,ho2022video}.

Transformer-based diffusion architectures such as DiT~\citep{peebles2023dit} demonstrate that diffusion models can be effectively implemented on tokenized representations. Meanwhile, video transformers including TimeSformer~\citep{bertasius2021timesformer}, VideoMAE~\citep{tong2022videomae}, and MAE-ST~\citep{feichtenhofer2022masked} have shown that tokenized video representations are well suited for capturing spatiotemporal dependencies. To further enhance temporal modeling with minimal computational overhead, lightweight temporal adapters inject temporal interactions into ViT blocks via depth-wise convolutions~\citep{pan2022stadapter}. Inspired by these advances, we represent historical crowd density maps as spatiotemporal tokens, employ temporal adapters to encode temporal dynamics, and adopt a DiT architecture to generate future density representations conditioned on the encoded history. In addition to the network architecture, the diffusion prediction target is also an important design choice. JiT~\citep{li2025back} shows that directly predicting clean targets can be more suitable than noise-related parameterizations for structured high-dimensional outputs, motivating our use of \(x\)-prediction.

\section{DirectCrowd}
\label{sec:method}

\subsection{Problem Definition and Framework Overview}

Following the standard crowd density forecasting setting~\citep{minoura2021density,fujii2025crowdmac}, given the observed crowd density maps over the past \(T_{\mathrm{obs}}\) timesteps, the goal is to predict the future crowd density maps over the subsequent \(T_{\mathrm{pred}}\) timesteps. We denote the observed sequence as \(\bm{C}_{\mathrm{obs}}=[c_1,\ldots,c_{T_{\mathrm{obs}}}]\) and the future sequence as \(\bm{C}_{\mathrm{pred}}=[c_{T_{\mathrm{obs}}+1},\ldots,c_{T_{\mathrm{obs}}+T_{\mathrm{pred}}}]\), where each \(c_{\tau}\) denotes the crowd density map at timestep \(\tau\).

Fig.~\ref{fig:overview} illustrates the overall pipeline of our DirectCrowd. During training, the observed and future density maps are concatenated into a raw crowd density sequence, denoted as \(\bm{C}=[\bm{C}_{\mathrm{obs}};\bm{C}_{\mathrm{pred}}]\). The sequence is then tokenized into density tokens \(\bm{X}\) using tubelet embedding~\citep{arnab2021vivit,tong2022videomae}. Following CrowdMAC~\citep{fujii2025crowdmac}, one of three training tasks---future prediction, past prediction, or interpolation---is randomly sampled, after which temporal-density-aware masking (TDM) is applied to obtain the visible tokens \(\bm{X}_{\mathrm{vis}}\). The visible tokens are encoded by the AST-former into hidden representations \(\bm{H}_{\mathrm{vis}}\), which are subsequently transformed by the CCL into condition representations \(\bm{H}_{\mathrm{cond}}\). Conditioned on \(\bm{H}_{\mathrm{cond}}\) and the diffusion time \(t\), DirectDiT learns to recover the full density maps from noisy patchified density tokens.

During inference, multi-task sampling and TDM are disabled and only the observed density maps are available. The AST-former and CCL produce the condition features from the observed sequence, after which DirectDiT starts from Gaussian noise and generates the future density maps.

\subsection{Masked Input Construction and Adaptive Spatio-Temporal Transformer}

\begin{figure}[t]
    \centering
    \includegraphics[width=0.95\linewidth]{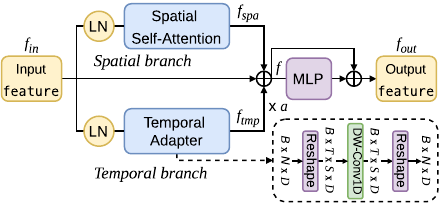}
    \caption{Adaptive Spatio-Temporal Block (AST block). LN denotes LayerNorm, DW Conv1D denotes depth-wise one-dimensional convolution and \(\oplus\) denotes residual addition.}
    \label{fig:ast_block}
\end{figure}

We first convert the full density sequence \(\bm{C}\) into a density-token sequence \(\bm{X}\in\mathbb{R}^{B\times N\times D}\) through tubelet embedding, where \(B\) is the batch size, \(N=T\times S\) is the total number of tokens, \(T\) is the number of temporal tubelet steps, \(S\) is the number of spatial tokens at each temporal step, and \(D\) is the channel dimension. Then, one of three learning tasks is randomly sampled at each training step. Taking future prediction task as an example (Fig.~\ref{fig:overview}), TDM masks a portion of the embedded tokens from the observed sequence, while the remaining tokens are retained as the visible tokens \(\bm{X}_{\mathrm{vis}}\). For the past prediction task, TDM instead masks a portion of the embedded tokens from the future sequence. For the interpolation task, TDM is applied to the entire density sequence. Assuming that \(\mathcal{V}\) denotes the remaining visible token index set, the visible tokens fed into the AST-former are denoted as \(\bm{X}_{\mathrm{vis}}=\bm{X}[\mathcal{V}]\).

Although the standard ViT encoder effectively models global token interactions, it lacks explicit temporal modeling to capture the temporal dependencies across neighboring frames~\citep{bertasius2021timesformer,Pei_2025_ICCV}, which are crucial for forecasting future crowd dynamics from masked observations. To address this limitation, we introduce an Adaptive Spatio-Temporal Transformer (AST-former) as the encoder. AST-former jointly models the spatial structures and temporal dynamics to produce visible features for subsequent condition construction.

In the AST-former, positional embeddings are first added to \(\bm{X}_{\mathrm{vis}}\), which are then processed by \(M\) stacked AST blocks and a final LayerNorm. Each AST block, illustrated in Fig.~\ref{fig:ast_block}, adopts a dual-branch architecture consisting of a spatial branch and a temporal branch. Then, the spatial and temporal branches first normalize the block input with separate LayerNorms. The spatial branch employs self-attention to capture global spatial interactions, while the temporal branch contains a lightweight temporal adapter to explicitly encode temporal dependencies across neighboring frames. Specifically, the temporal adapter reshapes the normalized visible features from \(\mathbb{R}^{B\times N\times D}\) into \(\mathbb{R}^{B\times T\times S\times D}\), applies a depthwise 1D convolution along the temporal dimension, and then reshapes the output back to the original token sequence. This design ensures that temporal convolution aggregates features from the same spatial location across neighboring frames. Given the block input \(\bm{f}_{\mathrm{in}}\), the spatial and temporal branches generate the corresponding features \(\bm{f}_{\mathrm{spa}}\) and \(\bm{f}_{\mathrm{tmp}}\), respectively. The fused spatiotemporal representation is obtained as \(\bm{f}=\bm{f}_{\mathrm{in}}+\bm{f}_{\mathrm{spa}} +a\bm{f}_{\mathrm{tmp}}\), where \(a\) is a learnable scaling factor that adaptively controls the contribution of the temporal branch. The block output is then computed through an MLP with a residual connection, \(\bm{f}_{\mathrm{out}}=\bm{f}+\mathrm{MLP}(\bm{f})\). After stacking \(M\) AST blocks, the AST-former produces the encoded visible features \(\bm{H}_{\mathrm{vis}}\in\mathbb{R}^{B\times|\mathcal{V}|\times D}\).

\subsection{Condition Construction Layer}

Since AST-former encodes only the visible tokens, its output is not directly aligned with the complete density-token sequence processed by the diffusion model. To bridge this dimensional mismatch, we introduce the Condition Construction Layer (CCL), which expands the sparse visible representations into dense conditioning signals with a shared embedding vector.

Specifically, the visible features \(\bm{H}_{\mathrm{vis}}\) are first linearly projected to \(\bm{H}_{\mathrm{proj}}\in\mathbb{R}^{B\times|\mathcal{V}|\times\frac{D}{2}}\) to match the feature dimension of the diffusion model. The projected features are then restored to their original token positions according to the visible index set \(\mathcal{V}\), while the remaining positions are initialized with a shared learnable embedding vector together with positional embeddings. This shared embedding vector is optimized jointly with the network to serve as an informative placeholder for the missing tokens during denoising. The resulting condition features \(\bm{H}_{\mathrm{cond}}\in\mathbb{R}^{B\times N\times\frac{D}{2}}\) form a dense conditioning sequence that is token-wise aligned with the complete density-token sequence \(\bm{X}\), providing fine-grained conditioning for the diffusion model.

\subsection{DirectDiT}

\begin{figure}[t]
    \centering
    \includegraphics[width=\linewidth]{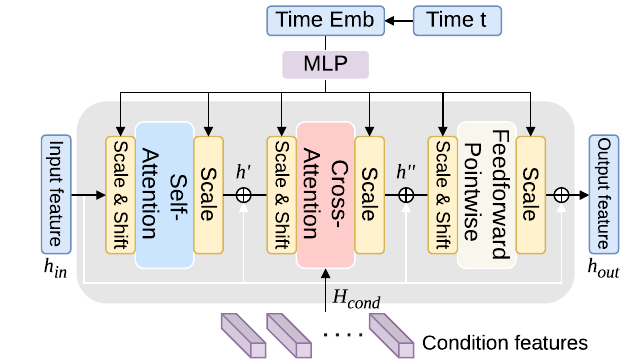}
    \caption{DirectBlock in DirectDiT, \(\oplus\) denotes residual addition.}
    \label{fig:decoder_block}
\end{figure}

Built on a conditional DiT architecture~\citep{peebles2023dit}, DirectDiT operates directly in the original high-dimensional density space rather than a compressed latent space and adopts the \(x\)-prediction paradigm~\citep{salimans2022progressive}.

As shown in Fig.~\ref{fig:overview}, DirectDiT takes the noisy density tokens \(\bm{z}_t\), the diffusion time \(t\), and the condition features \(\bm{H}_{\mathrm{cond}}\) as input to predict the clean density tokens:
\begin{equation}
    \hat{\bm{x}}_0 = \mathrm{DirectDiT}(\bm{z}_t, t, \bm{H}_{\mathrm{cond}}).
\end{equation}
The noisy density tokens \(\bm{z}_t\) are obtained through the diffusion process. Specifically, the clean density sequence \(\bm{C}\) is first patchified to obtain the density tokens \(\bm{x}_{\mathrm{gt}}\). To improve numerical stability during diffusion training, the density tokens are normalized as
\begin{equation}
    \bm{x}_0 = \mathrm{Norm}(\bm{x}_{\mathrm{gt}}) = \mathrm{clamp}\left(\bm{x}_{\mathrm{gt}}/\kappa - 1, -1, 1\right),
\end{equation}
where \(\kappa\) is a density scaling factor estimated from the training set, and \(\mathrm{clamp}(\cdot,-1,1)\) performs element-wise clipping to restrict the values to \([-1,1]\). The diffusion time \(t\in(0,1)\) controls the noise level and is sampled from a logit-normal distribution~\citep{esser2024scaling}, where \(s\sim\mathcal{N}(\mu,\sigma^2)\) and \(t=\mathrm{sigmoid}(s)\). Given the normalized density tokens \(\bm{x}_0\) and Gaussian noise \(\bm{\epsilon}\sim\mathcal{N}(\mathbf{0},\mathbf{I})\), the noisy density tokens are computed as
\begin{equation}
    \bm{z}_t = t\,\bm{x}_0 + (1-t)\,\bm{\epsilon}.
    \label{eq:noisy_density_tokens}
\end{equation}

DirectDiT first applies an input projection and adds positional embeddings to \(\bm{z}_t\) before passing the resulting tokens through \(L\) DirectBlocks (Fig.~\ref{fig:decoder_block}). Within each DirectBlock, the diffusion time \(t\) is encoded into a time embedding and fed into a modulation MLP to derive scale, shift, and residual scaling parameters that adaptively modulate the self-attention (SA), cross-attention (CA), and pointwise feedforward (FFN) modules:
\begin{equation}
\begin{aligned}
(&\gamma_{\mathrm{sa}}, \beta_{\mathrm{sa}}, g_{\mathrm{sa}}; \gamma_{\mathrm{ca}}, \beta_{\mathrm{ca}}, g_{\mathrm{ca}}; \gamma_{\mathrm{ffn}}, \beta_{\mathrm{ffn}}, g_{\mathrm{ffn}}) = \mathrm{MLP}(t),
\end{aligned}
\end{equation}
where scale \(\gamma\) and shift \(\beta\) modulate the LayerNorm outputs and \(g\) scales the residual connections for the corresponding module. Given input hidden representations \(\bm{h}_{\mathrm{in}}\), each DirectBlock computes
\begin{equation}
\begin{aligned}
\bm{h}' & = \bm{h}_{\mathrm{in}} + g_{\mathrm{sa}}\, \mathrm{SA}\!\left((1+\gamma_{\mathrm{sa}})\odot \mathrm{LN}(\bm{h}_{\mathrm{in}}) + \beta_{\mathrm{sa}}\right), \\
\bm{h}'' & = \bm{h}' + g_{\mathrm{ca}}\, \mathrm{CA}\!\left((1+\gamma_{\mathrm{ca}})\odot \mathrm{LN}(\bm{h}') + \beta_{\mathrm{ca}}, \bm{H}_{\mathrm{cond}}\right), \\
\bm{h}_{\mathrm{out}} & = \bm{h}'' + g_{\mathrm{ffn}}\, \mathrm{FFN}\!\left((1+\gamma_{\mathrm{ffn}})\odot \mathrm{LN}(\bm{h}'') + \beta_{\mathrm{ffn}}\right).
\end{aligned}
\end{equation}
where \(\mathrm{LN}\) denotes LayerNorm and \(\odot\) denotes element-wise multiplication. In the CA module, \(\bm{h}'\) serves as the query, while the condition features \(\bm{H}_{\mathrm{cond}}\) provide the key and value. Cross-attention is commonly employed to inject conditional information into diffusion transformers~\citep{chen2023pixart}. Unlike conventional cross-attention, which does not explicitly modulate the conditioning operation with the diffusion time, our design introduces time-dependent modulation into the cross-attention branch, enabling the model to adaptively control condition injection according to the current noise level. The output of final DirectBlock is subsequently projected by the final layer to generate clean density tokens \(\hat{\bm{x}}_0\).

\subsection{Overall Training Objective}
\label{sec:diff_count_objectives}

Directly predicting the clean density tokens does not require the diffusion objective to be imposed in the same space. Following~\citep{salimans2022progressive}, we impose the diffusion loss in velocity space rather than directly on clean density tokens, as this provides stable supervision across the diffusion process and facilitates optimization under varying noise levels. Moreover, we introduce a patch-wise count-aware loss to enforce local count consistency during diffusion.

The overall training objective consists of a velocity-space diffusion loss and a count-aware loss. \(v\)-loss is defined as
\begin{equation}
    \mathcal{L}_{\mathrm{diff}} = \left\|\hat{\bm{v}} - \bm{v}\right\|_2^2,
\end{equation}
where the target velocity \(\bm{v}\) and the predicted velocity \(\hat{\bm{v}}\) are formulated as
\begin{equation}
    \bm{v} = \frac{\bm{x}_0 - \bm{z}_t}{d(t)}, \qquad \hat{\bm{v}} = \frac{\hat{\bm{x}}_0 - \bm{z}_t}{d(t)}.
\end{equation}
Here, \(d(t)=\max(1-t,\delta)\) denotes the remaining time, where \(\delta\) prevents division by zero as \(t\rightarrow1\).

The count-aware loss is computed by \(L_1\) norm between the denormalized density tokens of \(\hat{\bm{x}}_0\) and \(\bm{x}_0\):
\begin{equation}
    \mathcal{L}_{\mathrm{cnt}} = \left\| \mathrm{Cnt}(\mathrm{Denorm}(\hat{\bm{x}}_0)) - \mathrm{Cnt}(\mathrm{Denorm}(\bm{x}_0)) \right\|_1,
\end{equation}
where \(\mathrm{Denorm}(\cdot)\) converts normalized tokens back to the original density scale, and \(\mathrm{Cnt}(\cdot)\) sums the density values within each token to obtain its local count. Since both \(\hat{\bm{v}}\) and \(\bm{v}\) in \(\mathcal{L}_{\mathrm{diff}}\) are divided by \(d(t)\), the velocity loss varies with the sampled diffusion time. To balance the two losses, we weight the count-aware loss by a batch-level factor \(\bar{w}\) derived from the sampled diffusion times, leading to the final objective \(\mathcal{L}=\mathcal{L}_{\mathrm{diff}}+ \lambda_{\mathrm{cnt}}\,\bar{w}\,\mathcal{L}_{\mathrm{cnt}}\), where \(\lambda_{\mathrm{cnt}}\) denotes the count-loss weight and
\begin{equation}
    \bar{w} = \frac{1}{B}\sum_{b=1}^{B}\frac{1}{d(t_b)^2}.
\end{equation}
where \(B\) is the batch size and \(t_b\) is the sampled diffusion time of the \(b\)-th training sample.

\section{Experiments}

\begin{table*}[t]
\centering
\setlength{\tabcolsep}{3.2pt}
{\small
\begin{tabular}{@{}lcccccccccc@{}}
\toprule
& \multicolumn{4}{c}{Trajectory Prediction} & \multicolumn{6}{c}{Crowd Density Forecasting} \\
\cmidrule(lr{0.5em}){2-5}\cmidrule(lr{0.5em}){6-11}
Dataset & \multicolumn{2}{c}{Y-Net} & \multicolumn{2}{c}{Social-Trans.} & \multicolumn{2}{c}{PDFN-ST} & \multicolumn{2}{c}{CrowdMAC} & \multicolumn{2}{c}{Ours} \\
\cmidrule(lr{0.5em}){2-3}\cmidrule(lr{0.5em}){4-5} \cmidrule(lr{0.5em}){6-7}\cmidrule(lr{0.5em}){8-9} \cmidrule(lr{0.5em}){10-11}
& \(AD_{JS}\) & \(FD_{JS}\) & \(AD_{JS}\) & \(FD_{JS}\) & \(AD_{JS}\) & \(FD_{JS}\) & \(AD_{JS}\) & \(FD_{JS}\) & \(AD_{JS}\) & \(FD_{JS}\) \\
\midrule
SDD & 0.098 & 0.144 & 0.083 & \textbf{0.106} & 0.072 & 0.158 & \underline{0.068} & 0.129 & \textbf{0.057} & \underline{0.109} \\
ETH-UCY & 0.346 & 0.464 & 0.318 & 0.426 & 0.444 & 0.670 & \underline{0.188} & \underline{0.250} & \textbf{0.118} & \textbf{0.207} \\
inD & 0.079 & 0.099 & 0.068 & \textbf{0.080} & 0.068 & \textbf{0.080} & \underline{0.064} & 0.116 & \textbf{0.051} & \underline{0.095} \\
JRDB & 0.118 & 0.164 & 0.090 & 0.113 & 0.080 & 0.121 & \underline{0.075} & \underline{0.104} & \textbf{0.063} & \textbf{0.093} \\
VSCrowd & 0.428 & 0.494 & 0.340 & 0.382 & 0.100 & 0.118 & \underline{0.094} & \underline{0.110} & \textbf{0.089} & \textbf{0.109} \\
FDST & -- & -- & -- & -- & 0.050 & 0.094 & \underline{0.039} & \underline{0.071} & \textbf{0.032} & \textbf{0.059} \\
CroHD & -- & -- & -- & -- & 0.039 & 0.049 & \underline{0.038} & \underline{0.046} & \textbf{0.035} & \textbf{0.044} \\
\bottomrule
\end{tabular}
}
\caption{Forecasting accuracy comparison on seven datasets. Best results are in bold and second-best results are underlined.}
\label{tab:forecasting_accuracy}
\end{table*}

\subsection{Experimental Settings}

\noindent\textbf{Datasets.} We evaluate DirectCrowd on seven datasets commonly used for crowd density forecasting evaluation. These datasets cover two types of scenarios. The first group consists of trajectory-based datasets, including ETH-UCY~\citep{pellegrini2010improving,leal2014learning}, Stanford Drone Dataset (SDD)~\citep{robicquet2016learning}, Intersection Drone Dataset (inD)~\citep{bock2020ind}, and JackRabbot Dataset (JRDB)~\citep{martin2021jrdb}. The second group contains crowd analysis datasets, including Fudan-ShanghaiTech (FDST)~\citep{fang2019locality}, Crowd of Heads Dataset (CroHD)~\citep{sundararaman2021tracking}, and surveillance-view Video Crowd dataset (VSCrowd)~\citep{li2022video}. We use the same set of datasets as CrowdMAC~\citep{fujii2025crowdmac}, enabling direct comparison with prior baselines. Since these datasets provide pedestrian or head position annotations rather than density maps, we generate crowd density maps from the annotated positions using the standard density-map construction protocol~\citep{minoura2021density,fujii2025crowdmac}, with a 2D Gaussian filter whose standard deviation is 3 pixels.

\noindent\textbf{Evaluation metrics.} As in prior crowd density forecasting work~\citep{fujii2025crowdmac}, we use Average Jensen--Shannon divergence ($AD_{JS}$) and Final Jensen--Shannon divergence ($FD_{JS}$) as evaluation metrics. $AD_{JS}$ measures average Jensen--Shannon divergence between predicted and ground-truth density maps over all \(T_{\mathrm{pred}}\) future timesteps, while $FD_{JS}$ measures divergence at the final prediction step. Lower values indicate better forecasting quality.

\noindent\textbf{Comparison methods.} We compare DirectCrowd with representative prior methods, including PDFN-ST (RA-L'21)~\citep{minoura2021density}, CrowdMAC (WACV'25)~\citep{fujii2025crowdmac}, Y-Net (ICCV'21)~\citep{mangalam2021goals}, and Social-Transmotion (ICLR'24)~\citep{saadatnejad2024social}. For trajectory prediction baselines, predicted trajectories are first converted into density maps before computing the forecasting metrics.

\noindent\textbf{Implementation details.} We resize density maps to \(80\times80\) and process each sequence as 20 frames, where \(T_{\mathrm{obs}}=8\) observed frames are used to predict \(T_{\mathrm{pred}}=12\) future frames. Spatiotemporal tubelet tokens are constructed with patch size 8 and tubelet size 4, and we use \(M=12\) AST blocks and \(L=4\) DirectBlocks. We adopt the masking protocol and TDM settings from CrowdMAC~\citep{fujii2025crowdmac}. For diffusion training, we adopt a linear noise schedule and set the count-loss weight to \(\lambda_{\mathrm{cnt}}=0.002\). We first train DirectCrowd from scratch on SDD with the AdamW optimizer~\citep{loshchilov2019decoupled} for 2000 epochs, using a batch size of 64 and an initial learning rate of \(5\times10^{-4}\). The SDD-trained checkpoint is then used to initialize models for the other datasets. We apply spatial augmentations to density maps, including rotation, scaling, horizontal flipping, and vertical flipping. At inference, DirectCrowd starts from Gaussian noise and generates a forecast. By default, each forecast is generated with a single sampling step, i.e., a single denoising step at inference time. The effect of sampling steps is analyzed in the parameter analysis.

\subsection{Forecasting Accuracy Comparison}
\label{sec:forecasting_accuracy}

We compare DirectCrowd with representative crowd density forecasting and trajectory prediction baselines on the seven evaluation datasets. As shown in Tab.~\ref{tab:forecasting_accuracy}, DirectCrowd achieves the best \(AD_{JS}\) on all seven datasets and obtains the best or second-best \(FD_{JS}\) results across all datasets. Compared with CrowdMAC, the strongest crowd density forecasting baseline, DirectCrowd improves both metrics across all datasets. On average, DirectCrowd reduces \(AD_{JS}\) from 0.081 to 0.064 and \(FD_{JS}\) from 0.118 to 0.102 compared with CrowdMAC, yielding relative reductions of approximately 21.4\% and 13.3\%, respectively. On SDD, DirectCrowd achieves \(AD_{JS}\)/\(FD_{JS}\) of 0.057/0.109, compared with 0.061/0.117 for the same backbone trained for deterministic regression without diffusion and 0.072/0.154 for a latent diffusion counterpart (a DiT operating in the latent space of a VAE and conditioned via cross-attention).

\begin{figure}[t]
\centering
\includegraphics[width=\linewidth]{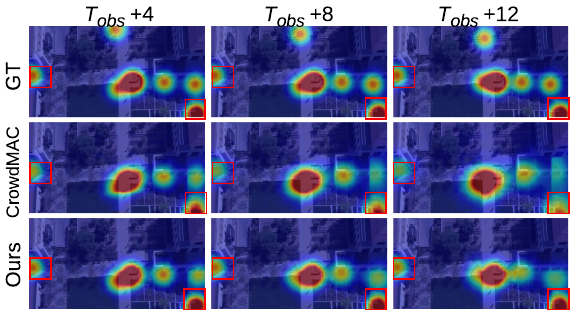}
\caption{Qualitative comparison on SDD. Boxes highlight local regions for comparing predicted density maps with the ground truth.}
\label{fig:qualitative_sdd}
\end{figure}

Fig.~\ref{fig:qualitative_sdd} visualizes density forecasting results on SDD at three future timesteps, where DirectCrowd more closely matches the ground truth in the highlighted regions and preserves sharp local density peaks over future timesteps.

\subsection{Prediction Target and Training Loss}
\label{sec:pred_loss_analysis}

\begin{table}[t]
\centering
\setlength{\tabcolsep}{4pt}
{\small
\begin{tabular}{@{}lcc@{}}
\toprule
& \(x\)-pred & \(v\)-pred \\
\cmidrule(lr{0.5em}){2-2}\cmidrule(lr{0.5em}){3-3}
\(x\)-loss &
\begin{minipage}[c]{0.4\linewidth}
\centering
\(\hat{\bm{x}}_0=\mathrm{DiT}(\bm{z}_t,t,\bm{H}_{\mathrm{cond}})\)\\
\(\mathcal{L}_x=\|\hat{\bm{x}}_0-\bm{x}_0\|_2^2\)
\end{minipage}
&
\begin{minipage}[c]{0.4\linewidth}
\centering
\(\hat{\bm{v}}=\mathrm{DiT}(\bm{z}_t,t,\bm{H}_{\mathrm{cond}})\)\\
\(\hat{\bm{x}}_0=\bm{z}_t+d(t)\hat{\bm{v}}\)\\
\(\mathcal{L}_x=\|\hat{\bm{x}}_0-\bm{x}_0\|_2^2\)
\end{minipage}
\\
\midrule
\(v\)-loss &
\begin{minipage}[c]{0.4\linewidth}
\centering
\(\hat{\bm{x}}_0=\mathrm{DiT}(\bm{z}_t,t,\bm{H}_{\mathrm{cond}})\)\\
\(\hat{\bm{v}}=(\hat{\bm{x}}_0-\bm{z}_t)/d(t)\)\\
\(\mathcal{L}_v=\|\hat{\bm{v}}-\bm{v}\|_2^2\)
\end{minipage}
&
\begin{minipage}[c]{0.4\linewidth}
\centering
\(\hat{\bm{v}}=\mathrm{DiT}(\bm{z}_t,t,\bm{H}_{\mathrm{cond}})\)\\
\(\mathcal{L}_v=\|\hat{\bm{v}}-\bm{v}\|_2^2\)
\end{minipage}
\\
\bottomrule
\end{tabular}
}
\caption{Prediction target and training loss combinations. \(\mathrm{DiT}(\cdot)\) denotes the DirectDiT.}
\label{tab:pred_loss_def}
\end{table}

JiT~\citep{li2025back} demonstrates that the prediction target (i.e., the denoising target) and the training objective can be decoupled. Motivated by this observation, we investigate the impact of different prediction target--loss function combinations for \textbf{DirectDiT}. Specifically, to fairly compare clean-target prediction with non-clean-target prediction, we consider \(x\)-prediction and \(v\)-prediction as representative prediction targets. Each prediction target is further optimized with both \(x\)-loss and \(v\)-loss, where the former minimizes the reconstruction error of clean targets and the latter optimizes the velocity representation. The resulting four target-loss combinations are summarized in Tab.~\ref{tab:pred_loss_def}. When the predicted target does not match the loss function, we transform the prediction into the corresponding representation using the conversion relationship derived from the diffusion objective.

Tab.~\ref{tab:pred_loss_results} shows consistent trends on SDD and FDST. \(x\)-prediction performs much better than \(v\)-prediction under both losses, and the latter fails to converge, yielding substantially larger divergence values on SDD. This is consistent with JiT~\citep{li2025back} and LF-DiT~\citep{baade2026latent}, which adopt \(x\)-prediction, because predicting a noise-related quantity such as the velocity collapses in high dimensions while predicting the clean target stays stable. Our density tokens are high-dimensional patch-level representations, so the same failure occurs here. Within the \(x\)-prediction setting, \(v\)-loss further improves performance over \(x\)-loss on both datasets. Therefore, DirectDiT adopts \(x\)-prediction with \(v\)-loss.

\begin{table}[t]
\centering
\setlength{\tabcolsep}{4pt}
{\small
\begin{tabular}{@{}llcccc@{}}
\toprule
Dataset & & \multicolumn{2}{c}{\(x\)-pred} & \multicolumn{2}{c}{\(v\)-pred} \\
\cmidrule(lr{0.5em}){3-4}\cmidrule(lr{0.5em}){5-6}
& & \(AD_{JS}\) & \(FD_{JS}\) & \(AD_{JS}\) & \(FD_{JS}\) \\
\midrule
SDD & \(x\)-loss & 0.058 & 0.112 & 1.111 & 1.114 \\
& \(v\)-loss & \textbf{0.057} & \textbf{0.109} & 1.115 & 1.122 \\
\midrule
FDST & \(x\)-loss & 0.034 & 0.063 & 0.612 & 0.617 \\
& \(v\)-loss & \textbf{0.032} & \textbf{0.059} & 0.606 & 0.613 \\
\bottomrule
\end{tabular}
}
\caption{Prediction target and loss analysis on SDD and FDST.}
\label{tab:pred_loss_results}
\end{table}

\subsection{Ablation Study}

\noindent\textbf{Effect of Condition Construction.} We examine the effects of the Condition Construction Layer (CCL) and the temporal branch (TB) in the AST-former. CCL restores visible features into condition features aligned with the complete density-token sequence, while TB introduces lightweight temporal cues into encoder features. We compare four variants with different combinations of these two components.

As shown in Tab.~\ref{tab:ablation_temporal}, removing both CCL and TB causes a clear performance drop, since the model lacks both complete condition construction and explicit temporal modeling in the encoder. Adding either component already improves over this baseline, and combining them achieves the best results on both SDD and FDST. On SDD, the full model reduces \(FD_{JS}\) from 0.205 to 0.109 and \(AD_{JS}\) from 0.110 to 0.057. On FDST, it also improves \(FD_{JS}\) from 0.108 to 0.059 and \(AD_{JS}\) from 0.069 to 0.032. These results indicate that CCL and TB provide complementary benefits for diffusion forecasting.

\begin{table}[t]
\centering
\setlength{\tabcolsep}{4pt}
{\small
\begin{tabular}{@{}cccccc@{}}
\toprule
\multicolumn{1}{@{}l}{Dataset} & & \multicolumn{2}{c}{SDD} & \multicolumn{2}{c}{FDST} \\
\cmidrule(lr{0.5em}){3-4}\cmidrule(lr{0.5em}){5-6}
CCL & TB & \(AD_{JS}\) & \(FD_{JS}\) & \(AD_{JS}\) & \(FD_{JS}\) \\
\midrule
-- & -- & 0.110 & 0.205 & 0.069 & 0.108 \\
-- & \checkmark & 0.059 & 0.115 & 0.033 & 0.061 \\
\checkmark & -- & 0.059 & 0.114 & 0.033 & 0.062 \\
\checkmark & \checkmark & \textbf{0.057} & \textbf{0.109} & \textbf{0.032} & \textbf{0.059} \\
\bottomrule
\end{tabular}
}
\caption{Ablation study of condition construction components.}
\label{tab:ablation_temporal}
\end{table}

\noindent\textbf{Effect of Cross-Attention Conditioning.} DirectDiT injects condition features through cross-attention. To evaluate this design, we compare it with an additive fusion baseline inspired by T2I-Adapter~\citep{mou2024t2i}, where condition features are added to noisy density tokens with diffusion time modulation. We further examine whether diffusion time modulation is necessary for cross-attention. To this end, we remove \(\gamma_{\mathrm{ca}}\), \(\beta_{\mathrm{ca}}\), and \(g_{\mathrm{ca}}\) from the cross-attention module while keeping the rest of DirectDiT unchanged.

As shown in Tab.~\ref{tab:ablation_ca}, additive fusion performs worse than cross-attention, and removing time modulation also degrades performance. These results support the cross-attention design with diffusion time modulation.

\begin{table}[t]
\centering
\setlength{\tabcolsep}{5pt}
{\small
\begin{tabular}{@{}lcccc@{}}
\toprule
Dataset & \multicolumn{2}{c}{SDD} & \multicolumn{2}{c}{FDST} \\
\cmidrule(lr{0.5em}){2-3}\cmidrule(lr{0.5em}){4-5}
& \(AD_{JS}\) & \(FD_{JS}\) & \(AD_{JS}\) & \(FD_{JS}\) \\
\midrule
Additive fusion & 0.063 & 0.123 & 0.040 & 0.073 \\
CA w/o mod. & 0.058 & 0.113 & 0.033 & 0.061 \\
CA w/ mod. & \textbf{0.057} & \textbf{0.109} & \textbf{0.032} & \textbf{0.059} \\
\bottomrule
\end{tabular}
}
\caption{Ablation study of cross-attention conditioning (CA: cross-attention; mod.: diffusion time modulation).}
\label{tab:ablation_ca}
\end{table}

\subsection{Parameter Analysis}
\label{sec:param_analysis}

\begin{figure}[t]
\centering
\begin{subfigure}{0.49\linewidth}
\centering
\includegraphics[height=0.63\linewidth]{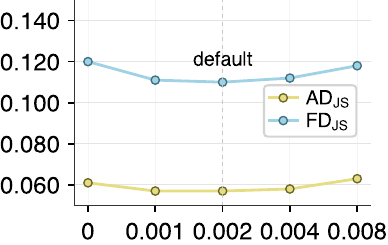}
\caption{}
\end{subfigure}
\begin{subfigure}{0.49\linewidth}
\centering
\includegraphics[height=0.63\linewidth]{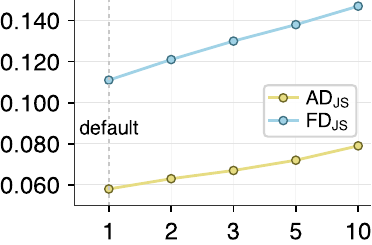}
\caption{}
\end{subfigure}
\caption{Parameter analysis on SDD. We study the effects of (a) count-loss weight and (b) sampling steps using \(AD_{JS}\) and \(FD_{JS}\). Lower values indicate better forecasting quality.}
\label{fig:param_analysis}
\end{figure}

\noindent\textbf{Effect of Count-Loss Weight.} The count-loss weight \(\lambda_{\mathrm{cnt}}\) controls the strength of the count-aware objective. A smaller value provides weaker count constraints, while a larger value may overemphasize count accuracy and affect spatial density allocation. We vary \(\lambda_{\mathrm{cnt}}\) around the default value \(0.002\). As shown in Fig.~\ref{fig:param_analysis}(a), the default value achieves the lowest \(AD_{JS}\) and \(FD_{JS}\). Removing the count loss or using an overly large weight degrades forecasting accuracy, indicating that the count constraint should not dominate the diffusion objective.

\noindent\textbf{Effect of Sampling Steps.} DirectCrowd uses single-step sampling by default for density forecasting. Under this default setting, each forecast is initialized from Gaussian noise. We vary the number of sampling steps at inference time to examine whether using a multi-step denoising process benefits crowd density forecasting. As shown in Fig.~\ref{fig:param_analysis}(b), our default single-step setting yields the lowest \(AD_{JS}\) and \(FD_{JS}\) among the settings tested on SDD. In a separate probabilistic evaluation with 20 samples per input and three denoising steps per sample, DirectCrowd achieves a lower continuous ranked probability score (CRPS)~\citep{gneiting2007strictly} than the same-backbone deterministic regressor (\(2.91\times10^{-4}\) vs.\ \(3.75\times10^{-4}\)).

\section{Conclusion}
\label{sec:conclusion}

We presented DirectCrowd, a conditional diffusion framework for crowd density forecasting. By combining direct clean-target prediction with a count-aware objective, DirectCrowd generates sharp and count-faithful future density maps under historical conditions. Experiments on seven datasets show consistent improvements over representative prior methods, suggesting that direct clean-target diffusion is promising for high-dimensional spatiotemporal prediction.

\section*{Acknowledgments}
This work was supported by the National Natural Science Foundation of China (62202235, 92470126, 62276139), the Jiangsu Provincial Science and Technology Major Project (BG2024042), and the Qing Lan Project.

\bibliography{main}

\clearpage
\appendix
\twocolumn[{\centering\fontsize{14pt}{16pt}\selectfont\bfseries Technical Appendix\par\vspace{30pt}}]
\section{Additional Related Work}

\subsection{Trajectory-Based Crowd Forecasting}

Early studies on crowd motion forecasting mainly formulate the task as trajectory prediction~\citep{alahi2016social,gupta2018social,mangalam2021goals,salzmann2020trajectronpp}, where future pedestrian motion is estimated from observed individual trajectories. These methods model social interactions, scene context, and multimodal future trajectories, and achieve strong performance when reliable trajectories are available. However, their applicability in real-world crowded scenes is limited by the dependence on robust upstream detection and tracking, since inaccurate detections and fragmented tracks can substantially degrade the downstream prediction task. To avoid explicit trajectory dependence, density-based forecasting~\citep{minoura2021density,fujii2025crowdmac} predicts how crowd density maps evolve over time from historical density maps, rather than forecasting individual trajectories.

\section{Additional Experimental Results}

\makeatletter
\setlength{\@dblfptop}{0pt}
\setlength{\@dblfpsep}{12pt}
\setlength{\@dblfpbot}{0pt plus 1fil}
\makeatother

\subsection{Additional Implementation Details}

All experiments were implemented in Python 3.9 using PyTorch 2.8.0, torchvision 0.23.0, and CUDA 12.8. Each model was trained on one NVIDIA RTX 4090 (24 GB) or RTX 5090 (32 GB) GPU. Unless otherwise specified, we report results with training seed 0. Other training seeds yielded comparable results on representative settings; we do not report standard deviations across training runs. With model weights fixed, the standard deviation across three inference seeds was below \(0.0005\) for every DirectCrowd \(AD_{JS}\) and \(FD_{JS}\) entry in Table~1 of the main paper. We use feature dimensions of 384 and 192 for the AST-former and DirectDiT, respectively, with 6 and 3 attention heads. For diffusion training, we use a logit-normal time distribution with \(\mu=-0.8\) and \(\sigma=0.8\), and set the denominator clipping threshold to \(\delta=0.05\). We use a density scale of \(\kappa=0.12\) for diffusion normalization.

\subsection{Recent Trajectory Forecasting Baselines}

We report SDD results for recent trajectory forecasting baselines evaluated using the trajectory-to-density protocol adopted for the main-table comparison. Using author-released model weights, Social-Mamba (ECCV'26)~\citep{luan2026socialmamba} and DD-MDN (ICRA'26)~\citep{hetzel2026ddmdn} achieve \(AD_{JS}/FD_{JS}\) scores of \(0.080/0.134\) and \(0.078/0.128\), respectively. Each method predicts 20 trajectory samples, which are rendered as density maps using the ground-truth Gaussian kernel and averaged across the 20 samples. These methods predict only pedestrians with complete observed histories, whereas the ground-truth density maps include all pedestrians. For reference, DirectCrowd operates directly on density maps and obtains \(0.057/0.109\) on SDD.

\subsection{AST-former Design}

Each AST block retains standard self-attention over the visible tokens and adds a lightweight temporal convolution in parallel. ST-Adapter~\citep{pan2022stadapter} places a residual adapter with a depthwise 3D convolution in series with the subsequent self-attention layer. TimeSformer~\citep{bertasius2021timesformer} applies temporal and then spatial attention in its divided-attention blocks. MAE-ST~\citep{feichtenhofer2022masked} uses spatiotemporal patches and applies standard ViT self-attention over the visible tokens. In our design, a learnable scale controls the contribution of the temporal branch. The temporal branch initially contributes zero, so the block starts with the behavior of a standard ViT block.

Before reshaping and temporal convolution, the temporal branch of each AST block places the visible features at their original positions in a zero-filled \(T\times S\) grid to preserve spatial correspondence. It then applies a depthwise temporal convolution with kernel size 3 at each spatial location and retains the outputs at visible positions.

\subsection{Computational Cost}

We compare DirectCrowd and CrowdMAC on the same SDD forecasting task: 20 density maps of size \(80\times80\), with 200 visible tokens and 300 masked or future tokens. We evaluate DirectCrowd with its default inference settings. Both models use one forward pass per forecast. We count operations for a single input, treating one multiply--accumulate as two FLOPs. We measure inference latency for both models in FP16 with a batch size of 64.

\begin{table}[t]
\centering
\setlength{\tabcolsep}{3pt}
\small
\begin{tabular}{@{}lrrrr@{}}
\toprule
Method & Params (M) & GMACs & GFLOPs & ms/batch \\
\midrule
CrowdMAC & 23.29 & 4.68 & 9.36 & 13.5 \\
DirectCrowd & 25.51 & 5.43 & 10.85 & 11.0 \\
\bottomrule
\end{tabular}
\caption{Inference cost on SDD. Operation counts are per forecast; latency is the median time per batch of 64 forecasts in FP16 on an NVIDIA RTX 5090 GPU (32~GB).}
\label{tab:computational_cost}
\end{table}

DirectCrowd uses cross-attention and predicts all 500 tokens, whereas CrowdMAC predicts only the 300 masked or future tokens. Although DirectCrowd has \(9.5\%\) more parameters and requires \(16.0\%\) more arithmetic operations per forecast, its measured batch latency is approximately \(19\%\) lower under this setting (Tab.~\ref{tab:computational_cost}). FLOPs count arithmetic operations but do not measure how efficiently the GPU executes them.

\subsection{Comparison of Forecasting Variants}

Tab.~\ref{tab:forecasting_variants} compares five models on SDD. The first two rows test whether the AST-former alone improves CrowdMAC~\citep{fujii2025crowdmac}. We replace only its encoder, retaining the deterministic reconstruction decoder and training objective. Both divergence metrics are slightly higher with the AST-former than with the original encoder. One possibility is that the temporal cues captured by the AST-former are more useful for conditioning DirectDiT than for deterministic reconstruction in CrowdMAC.

The remaining rows compare DirectCrowd with the two variants reported in the main paper. We train the same backbone for deterministic regression without diffusion, using a zero decoder input and fixing the diffusion time \(t\) at zero. The latent diffusion variant uses a VAE whose encoder and decoder each consist of four Transformer blocks. An eight-block DiT denoises the latent representation, conditioning on historical features via cross-attention. DirectCrowd yields lower forecasting divergence than either variant on both metrics.

On SDD, the VAE used in the latent diffusion variant reconstructs density maps with \(AD_{JS}=0.0008\) and \(FD_{JS}=0.0007\). These low errors suggest that VAE reconstruction alone is unlikely to explain the forecasting gap. One possible explanation is that fine-grained spatial details are harder to recover when denoising in a compressed latent space than when denoising directly in density space.

\begin{table}[t]
\centering
\setlength{\tabcolsep}{5pt}
\small
\begin{tabular}{@{}lcc@{}}
\toprule
Method & \(AD_{JS}\) & \(FD_{JS}\) \\
\midrule
CrowdMAC & 0.074 & 0.136 \\
CrowdMAC w/ AST-former & 0.075 & 0.142 \\
\midrule
Deterministic regressor (same backbone) & 0.061 & 0.117 \\
Latent diffusion (VAE + DiT) & 0.072 & 0.154 \\
DirectCrowd & \textbf{0.057} & \textbf{0.109} \\
\bottomrule
\end{tabular}
\caption{Forecasting variants on SDD. We trained both CrowdMAC models under its official protocol; the main benchmark table instead reports the published CrowdMAC results. Lower values are better.}
\label{tab:forecasting_variants}
\end{table}

\subsection{Evaluation Metric Implementation}

Following the evaluation implementation of CrowdMAC~\citep{fujii2025crowdmac}, let \(P\) and \(Q\) be the ground-truth and predicted density maps for one future frame and \(R\) their average. For a density map \(A\), we add \(\eta_{JS}=10^{-10}\) to each pixel and normalize over all pixels to obtain \(\widetilde{A}\).
\begin{equation}
    \widetilde{A}
    =
    \frac{A+\eta_{JS}}
    {\sum_{i,j}(A_{ij}+\eta_{JS})},
    \qquad
    R=\frac{P+Q}{2}.
\end{equation}
With \(D_{KL}\) denoting the Kullback--Leibler divergence, the per-frame score is
\begin{equation}
    D_{JS}(P,Q)
    = \tfrac{1}{2}D_{KL}(\widetilde{P}\|\widetilde{R})
    + \tfrac{1}{2}D_{KL}(\widetilde{Q}\|\widetilde{R}).
\end{equation}
Because the density maps are averaged before normalization, maps with unequal total mass can yield a score above the standard Jensen--Shannon upper bound of \(\ln 2\). \(AD_{JS}\) averages \(D_{JS}\) over all future frames, whereas \(FD_{JS}\) reports \(D_{JS}\) at the final frame. These spatially normalized metrics primarily evaluate density allocation.

\subsection{Normalization}

The implementation internally multiplies density maps by \(100\) and uses a threshold of \(12\), which is equivalent to \(\kappa=12/100=0.12\):
\begin{equation}
    \bm{x}_0
    =
    \mathrm{clamp}\left(
    \bm{x}_{\mathrm{gt}}/\kappa-1,-1,1\right).
\end{equation}
The clamp saturates target values above \(2\kappa\). At inference, the predicted tokens are mapped back to the original density scale and projected onto the nonnegative range.

\subsection{Count Error Analysis}

The \(v\)-loss provides DirectCrowd's main training signal, and the count-aware loss supervises local counts. An overestimate in one region can offset an underestimate in another, so the total count can be correct despite local count errors. We therefore supervise the density mass within each patch to avoid cancellation across patches. Each density token covers four frames and an \(8\times8\) spatial patch. We sum the density values within each denormalized \(4\times8\times8\) token and apply an \(L_1\) loss between the predicted and ground-truth patch counts. On SDD, the count-loss weight analysis in the main paper shows that this local supervision improves the predicted spatial distribution. The default weight yields lower \(AD_{JS}\) and \(FD_{JS}\) than omitting the loss.

We also examine whether the count-aware loss improves frame-level total-count accuracy on FDST, which is used in both crowd density forecasting and video crowd counting. We sum each complete future density map to obtain the frame-level count and compute mean absolute error (MAE) and root mean squared error (RMSE) between the predicted and ground-truth counts. Tab.~\ref{tab:count_error} includes CrowdMAC, a density forecasting baseline trained with MSE loss on density tokens, and DSTI (TMM'26)~\citep{ling2026dsti} as a representative video crowd counting reference. Given the differences in training objectives and task settings, we use the cross-method comparison solely as a reference for count accuracy. We find that adding the count-aware loss to DirectCrowd yields a modest improvement, with MAE decreasing from 1.33 to 1.32 and RMSE from 1.81 to 1.76.

\begin{table}[t]
\centering
\setlength{\tabcolsep}{5pt}
\small
\begin{tabular}{@{}lcc@{}}
\toprule
Method & MAE \(\downarrow\) & RMSE \(\downarrow\) \\
\midrule
CrowdMAC & 1.36 & 1.88 \\
DSTI & 1.33 & 1.71 \\
DirectCrowd w/o count loss & 1.33 & 1.81 \\
DirectCrowd & 1.32 & 1.76 \\
\bottomrule
\end{tabular}
\caption{Count error analysis on FDST.}
\label{tab:count_error}
\end{table}

\subsection{Performance under Controlled Input Corruption}

\begin{table*}[!t]
\centering
\setlength{\tabcolsep}{4.5pt}
\small
\begin{tabular}{@{}lcccccc@{}}
\toprule
Corruption & \(r\) & Effective \(r\) & \multicolumn{2}{c}{DirectCrowd} & \multicolumn{2}{c}{CrowdMAC} \\
\cmidrule(lr){4-5}\cmidrule(l){6-7}
& & & \(AD_{JS}\) & \(FD_{JS}\) & \(AD_{JS}\) & \(FD_{JS}\) \\
\midrule
Clean & 0.0 & 0.0000 & \(0.0546\) & \(0.1042\) & \(0.0680\) & \(0.1291\) \\
\midrule
Missing & 0.1 & 0.0868 & \(0.0753\pm0.0013\) & \(0.1291\pm0.0015\) & \(0.0869\pm0.0007\) & \(0.1535\pm0.0008\) \\
& 0.2 & 0.1892 & \(0.1060\pm0.0019\) & \(0.1625\pm0.0014\) & \(0.1117\pm0.0013\) & \(0.1812\pm0.0013\) \\
& 0.3 & 0.2872 & \(0.1329\pm0.0017\) & \(0.1913\pm0.0008\) & \(0.1344\pm0.0014\) & \(0.2046\pm0.0010\) \\
& 0.4 & 0.3896 & \(0.1664\pm0.0003\) & \(0.2256\pm0.0008\) & \(0.1593\pm0.0008\) & \(0.2283\pm0.0011\) \\
\midrule
Position perturbation & 0.1 & 0.0868 & \(0.0588\pm0.0005\) & \(0.1112\pm0.0007\) & \(0.0732\pm0.0002\) & \(0.1378\pm0.0001\) \\
& 0.2 & 0.1892 & \(0.0648\pm0.0001\) & \(0.1208\pm0.0002\) & \(0.0796\pm0.0003\) & \(0.1478\pm0.0004\) \\
& 0.3 & 0.2872 & \(0.0705\pm0.0001\) & \(0.1300\pm0.0004\) & \(0.0856\pm0.0001\) & \(0.1571\pm0.0003\) \\
& 0.4 & 0.3896 & \(0.0770\pm0.0003\) & \(0.1402\pm0.0003\) & \(0.0916\pm0.0003\) & \(0.1662\pm0.0006\) \\
\bottomrule
\end{tabular}
\caption{Forecasting on a fixed subset of 1,000 SDD test windows with missing observations or perturbed positions. Effective \(r\) denotes the realized corruption rate among observed annotations. We evaluate both models with the same corrupted observations and forecasting masks. For \(r>0\), we report the mean \(\pm\) sample standard deviation across three corruption seeds, and for \(r=0\), we report a single clean evaluation. Lower values are better.}
\label{tab:imperfect_observations}
\end{table*}

\begin{table*}[!t]
\centering
\setlength{\tabcolsep}{7pt}
\small
\begin{tabular}{@{}llccccc@{}}
\toprule
Scope & Method & Peak Precision \(\uparrow\) & Peak Recall \(\uparrow\) & Peak F1 \(\uparrow\) & Localization Error \(\downarrow\) & HFE \(\downarrow\) \\
\midrule
All future frames & DirectCrowd & \textbf{0.8841} & \textbf{0.8359} & \textbf{0.8471} & \textbf{1.0925} & \textbf{309.52} \\
& CrowdMAC & 0.8492 & 0.7961 & 0.8092 & 1.1976 & 386.93 \\
\midrule
Final frame & DirectCrowd & \textbf{0.7649} & \textbf{0.6837} & \textbf{0.7029} & \textbf{1.5099} & \textbf{397.80} \\
& CrowdMAC & 0.6885 & 0.6303 & 0.6393 & 1.5857 & 474.06 \\
\bottomrule
\end{tabular}
\caption{Quantitative sharpness comparison on SDD. Localization error is measured in pixels on the \(80\times80\) density maps. Best results are in bold.}
\label{tab:sharpness}
\end{table*}

We evaluate robustness on a fixed subset of 1,000 overlapping SDD test windows covering all 17 test sequences. Each window contains 8 observed frames and 12 future target frames. For each window, let \(N_{\mathrm{obs}}\) be the total number of pedestrian position annotations across its 8 observed frames and \(r\) the target fraction of those annotations to corrupt. We evaluate the two corruption modes separately. In each mode, we randomly select \(\lfloor N_{\mathrm{obs}}r\rfloor\) annotations per window. In the missing-observation setting, we remove all selected annotations. For position perturbation, we shift each selected position by an independent 2D Gaussian displacement with a standard deviation of one pixel along each axis of the \(80\times80\) density-map grid. We generate the observed density maps from the corrupted annotations using the same procedure as in the main experiments. The original future density maps serve as ground truth.

We use \(r=0\) as the clean baseline and test \(r\in\{0.1,0.2,0.3,0.4\}\) for each corruption mode. For each corruption ratio \(r>0\) and each corruption mode, we generate three sets of corrupted inputs using corruption seeds 0, 1, and 2. We compare DirectCrowd and CrowdMAC on these inputs, keeping DirectCrowd's initial noise fixed across corruption settings. Tab.~\ref{tab:imperfect_observations} reports the mean and sample standard deviation across these seeds; the shared clean baseline is evaluated once.

Under the controlled corruption protocol, DirectCrowd achieves lower absolute divergence than CrowdMAC except for \(AD_{JS}\) under missing-observation corruption at \(r=0.4\). These results show that DirectCrowd maintains strong forecasting accuracy under imperfect observations.

\subsection{Quantitative Sharpness Analysis}

To assess whether predictions preserve local density peaks and fine spatial details, we evaluate DirectCrowd and CrowdMAC on the same ordered set of 9,097 overlapping SDD test windows from 17 source sequences, with 12 future frames per window.

We normalize each nonnegative density map to unit sum. For each frame, we search the predicted and ground-truth maps separately for local maxima, including border pixels in the search. We set the detection threshold to \(10\%\) of each map's own maximum density to filter out weak local maxima. Within each map, we require detected peaks to be at least 3 pixels apart to avoid duplicate detections. We then match peaks across the two maps one-to-one using the Hungarian algorithm, with a maximum matching distance of 4 pixels. We report peak precision, recall, and F1, as well as the mean Euclidean distance between matched peaks (localization error). Metrics are computed per frame, averaged within each source sequence, and then averaged across sequences. We also measure high-frequency detail using the high-frequency error (HFE):
\begin{equation}
    \mathrm{HFE}(P,Q)=
    \frac{\left\|\bm{M}_{h}\odot
    \left(\left|\mathcal{F}(Q)\right|-
    \left|\mathcal{F}(P)\right|\right)\right\|_2}
    {\left\|\bm{M}_{h}\odot
    \left|\mathcal{F}(P)\right|\right\|_2+\epsilon_{\mathrm{HFE}}}.
\end{equation}
Here, \(P\) and \(Q\) are the ground-truth and predicted density maps, \(\mathcal{F}\) is the 2D Fourier transform, and \(\bm{M}_{h}\) selects radial frequencies of at least \(0.25\) cycles per pixel. We set \(\epsilon_{\mathrm{HFE}}=10^{-10}\) to prevent division by zero. Lower HFE indicates a closer match to the ground-truth high-frequency magnitude spectrum. HFE is a relative spectral error, not a percentage, and can be large when the ground-truth high-frequency energy is small. Across all future frames and at the final frame, DirectCrowd achieves higher peak precision, recall, and F1 than CrowdMAC, along with lower localization error and HFE (Tab.~\ref{tab:sharpness}). 

\begin{table*}[!t]
\centering
\setlength{\tabcolsep}{12pt}
\small
\begin{tabular}{@{}lcc@{}}
\toprule
& \multicolumn{2}{c}{DirectCrowd \(-\) CrowdMAC} \\
\cmidrule(l){2-3}
Metric & All future frames & Final frame \\
\midrule
Peak F1 \(\uparrow\) & \(+0.0379\ [0.0271,0.0513]\) & \(+0.0635\ [0.0491,0.0791]\) \\
Localization Error \(\downarrow\) & \(-0.1052\ [-0.1670,-0.0316]\) & \(-0.0758\ [-0.1686,0.0499]\) \\
HFE \(\downarrow\) & \(-77.41\ [-125.31,-37.45]\) & \(-76.27\ [-127.38,-33.08]\) \\
\bottomrule
\end{tabular}
\caption{Paired differences (\(\Delta=\mathrm{DirectCrowd}-\mathrm{CrowdMAC}\)) with 95\% sequence-level bootstrap confidence intervals. Higher peak F1 and lower errors indicate better performance.}
\label{tab:sharpness_differences}
\end{table*}

Overlapping windows from the same source sequence share frames, so we use each source sequence as the unit of resampling. In each bootstrap replicate, we sample 17 sequences with replacement and compute the difference in mean scores between DirectCrowd and CrowdMAC using the same sampled sequences for both models. Tab.~\ref{tab:sharpness_differences} reports the paired differences in mean scores and their 95\% confidence intervals estimated from 2,000 such replicates. The paired 95\% confidence intervals support DirectCrowd's higher peak F1 and lower HFE both across all future frames and at the final frame. For matched peaks, the corresponding interval also supports lower localization error across all future frames, although the final-frame difference is inconclusive.

DirectCrowd's advantage in peak F1 persists across all three tested detection thresholds. At \(5\%\), \(10\%\), and \(20\%\) of each map's maximum density, its peak F1 scores across all future frames are \(0.8472\), \(0.8471\), and \(0.8401\), respectively, compared with \(0.8036\), \(0.8092\), and \(0.8045\) for CrowdMAC. Overall, DirectCrowd better preserves local density peaks and more closely matches the ground-truth high-frequency magnitude spectrum on SDD.

\subsection{Sampling Procedure and Default Setting}

We use an Euler sampler with Heun corrections at all but the final step. Starting from \(\bm{z}_0\sim\mathcal{N}(\bm{0},\bm{I})\), we use the \(K\) model-evaluation times \(t_i=i/K\) for \(i=0,\ldots,K-1\), with step size \(\Delta t=1/K\). At each step, the Euler predictor is
\begin{equation}
\begin{gathered}
    \hat{\bm{x}}_i =
    \mathrm{DirectDiT}(\bm{z}_i,t_i,\bm{H}_{\mathrm{cond}}),\\
    \hat{\bm{v}}_i =
    \frac{\hat{\bm{x}}_i-\bm{z}_i}{\max(1-t_i,\eta)},\\
    \tilde{\bm{z}}_{i+1} =
    \bm{z}_i+\Delta t\,\hat{\bm{v}}_i,
\end{gathered}
\end{equation}
where \(\eta=10^{-5}\) prevents numerical division by zero. For all but the final step, we apply a Heun correction:
\begin{equation}
\begin{gathered}
    \tilde{\bm{v}}_{i+1} =
    \frac{\mathrm{DirectDiT}(\tilde{\bm{z}}_{i+1},t_{i+1},
    \bm{H}_{\mathrm{cond}})-\tilde{\bm{z}}_{i+1}}
    {\max(1-t_{i+1},\eta)},\\
    \bm{z}_{i+1} =
    \bm{z}_i+\frac{\Delta t}{2}
    \left(\hat{\bm{v}}_i+\tilde{\bm{v}}_{i+1}\right).
\end{gathered}
\end{equation}
The final step uses the Euler prediction \(\bm{z}_{i+1}=\tilde{\bm{z}}_{i+1}\). When \(K=1\), this update reduces to
\begin{equation}
    \bm{z}_1 =
    \mathrm{DirectDiT}(\bm{z}_0,0,\bm{H}_{\mathrm{cond}}),
\end{equation}
which is the single-step inference used by DirectCrowd.

We use one denoising step by default because it yields the lowest \(AD_{JS}\) and \(FD_{JS}\) among the settings tested on SDD (Fig.~\ref{fig:param_analysis}(b)) and requires only one DirectDiT forward pass. Multi-step sampling can produce different future predictions, whereas \(AD_{JS}\) and \(FD_{JS}\) compare each prediction with the single observed future; a plausible alternative may therefore receive a higher divergence score. This preference for one-step sampling is specific to these divergence measures. Choosing one step does not mean that DirectCrowd learns only a single future: trained across diffusion noise levels, it learns a distribution over plausible futures, and multi-step sampling from different initial noise draws produces diverse forecasts. The main paper separately evaluates this distribution using CRPS, with 20 samples per input and three denoising steps per sample. The preferred sampling strategy can depend on the evaluation criterion; perceptual measures such as LPIPS, commonly used in RGB image tasks, may favor multi-step sampling.

\end{document}